\documentclass[letterpaper]{article} 
\usepackage{aaai2027}  
\usepackage[hyphens]{url}  
\usepackage{graphicx} 
\usepackage{amsmath}
\usepackage{amssymb}
\usepackage{multirow}
\usepackage{threeparttable}
\usepackage{booktabs}
\usepackage{subcaption}
\usepackage{tabularx}
\usepackage{booktabs}
\usepackage{multirow}
\usepackage{pifont}
\newcommand{\cmark}{\ding{51}}
\newcommand{\xmark}{\ding{55}}
\usepackage{natbib}  
\usepackage{caption} 
\usepackage{algorithm}
\usepackage{algorithmic}

\usepackage{newfloat}
\usepackage{listings}
\DeclareCaptionStyle{ruled}{labelfont=normalfont,labelsep=colon,strut=off} 
\floatstyle{ruled}
\newfloat{listing}{tb}{lst}{}
\floatname{listing}{Listing}

\usepackage{booktabs}

\title{TopoPath-Zero: Topology-Constrained Multi-Vision-Language Reasoning for Label-Free Histopathology Tissue Segmentation}
\author{
    Guodong Pan\textsuperscript{\rm 1,3},
    Hualong Zhang\textsuperscript{\rm 1,3},
    Zihan Huan\textsuperscript{\rm 1,3},
    Siyang Feng\textsuperscript{\rm 1,3},
    Yang Zheng\textsuperscript{\rm 4},
    Rushi Lan\textsuperscript{\rm 1,2}\thanks{Corresponding author.},
    Xipeng Pan\textsuperscript{\rm 1,3}
}
\affiliations{
    \textsuperscript{\rm 1} Guangxi Key Laboratory of Image and Graphic Intelligent Processing,
    Guilin University of Electronic Technology, Guilin 541004, China\\
    \textsuperscript{\rm 2} International Joint Research Laboratory of Spatio-temporal Information
    and Intelligent Location Services, Guilin University of Electronic Technology,
    Guilin 541004, China\\
    \textsuperscript{\rm 3} School of Computer Science and Information Security,
    Guilin University of Electronic Technology, Guilin 541004, China\\
    \textsuperscript{\rm 4} Institute of Automation, Chinese Academy of Sciences,
    Beijing 100190, China\\
    rslan@guet.edu.cn
}

\begin{document}

\maketitle

\begin{abstract}
Zero-shot histopathology tissue segmentation reduces dependence on costly pixel-level annotations, making it valuable for scalable computational pathology. However, existing VLM-based methods struggle with morphological and staining variations, often producing fragmented masks, confusing similar tissues, and missing tumor-associated stroma. To address these challenges, we propose TopoPath-Zero, a training-free multi-VLM reasoning framework for label-free histopathology tissue segmentation. Specifically, Multi-VLM Semantic Arbitration integrates complementary zero-shot predictions from pathology VLMs through fixed class-aware routing, reducing model-specific semantic bias without target supervision. To restore morphologically plausible tissue structures, Stain-Topology Refinement combines H\&E stain cues, image-adaptive class prototypes, and multi-scale superpixels to conservatively correct locally inconsistent regions. Finally, Source-Aware Dual-DINO Rescue exploits frozen DINO feature spaces to recover missed stromal regions using source-dependent conversion rules and pathology plausibility gates, followed by class-aware topology cleanup. Experiments on LUAD-HistoSeg and GCSS-WSSS demonstrate that TopoPath-Zero outperforms existing zero-shot segmentation methods.
\end{abstract}
\begin{figure}[!t]
    \centering
    \includegraphics[width=\linewidth]{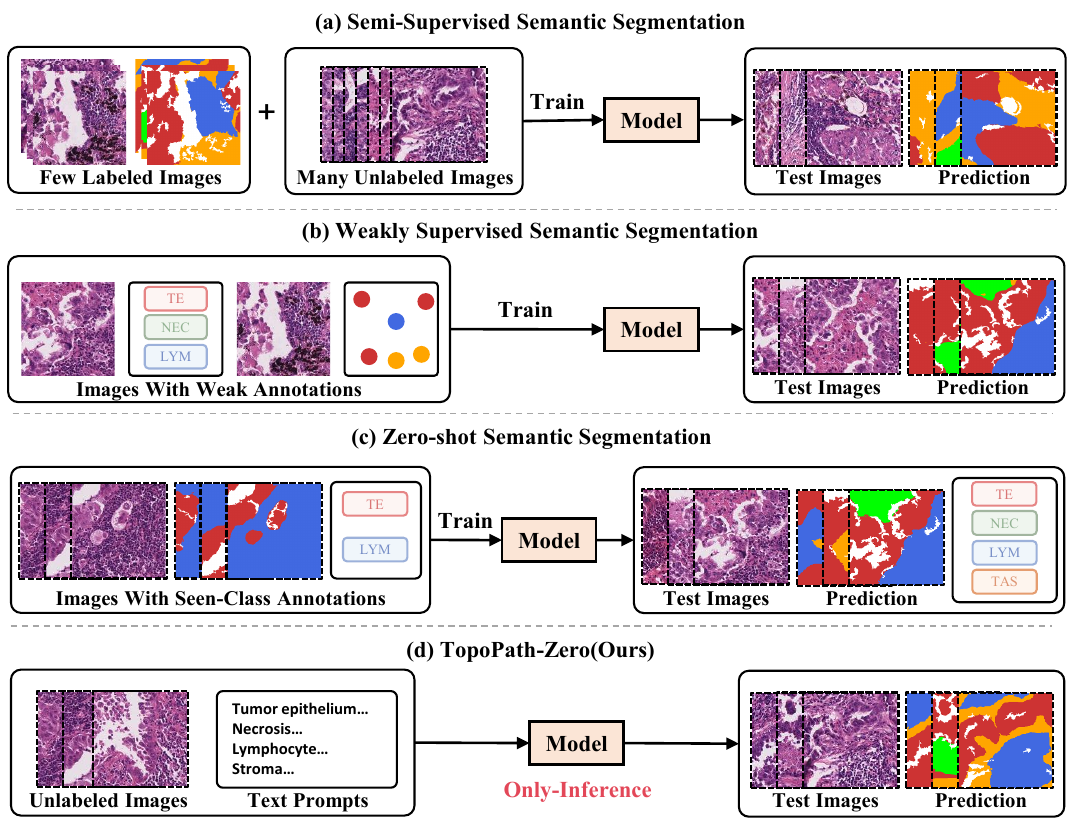}
    \caption{Comparison of label-efficient tissue segmentation paradigms.
    (a) Semi-supervised segmentation trains on few pixel-wise annotated
    and many unlabeled images.
    (b) Weakly supervised segmentation uses coarse rather than dense
    pixel-level annotations.
    (c) Conventional zero-shot segmentation learns from seen-class
    pixel annotations and class semantics to transfer to unseen classes.
    (d) TopoPath-Zero combines unlabeled H\&E images and tissue text
    prompts for training-free inference without target annotations
    or task-specific training.}
    \label{fig:paradigm-comparison}
\end{figure}
\section{Introduction}

Histopathological tissue segmentation delineates tumor epithelium, necrosis,
lymphoid tissue, and tumor-associated stroma for quantitative analysis of the
tumor microenvironment. However, obtaining dense masks requires pathologists
to trace irregular tissue boundaries under substantial variations in
morphology, staining, and scanner response. Although pathology foundation
models and self-supervised pretraining have improved representation
transferability
\cite{wang2023retccl,chen2024uni,lu2024conch}, reliable dense prediction
without target annotations remains challenging. Existing label-efficient
paradigms reduce but do not eliminate supervision. As summarized in
Fig.~\ref{fig:paradigm-comparison}, semi-supervised methods retain a subset of
dense masks \cite{chen2021cps,yang2023unimatch}, weakly supervised methods rely
on coarse annotations
\cite{han2022multi,feng2025wave,li2026vslp}, and conventional zero-shot
segmentation learns dense localization from seen-class masks before transfer
\cite{zhou2023zegclip,tang2025aczerots}. In contrast, our setting permits no
target annotations, task-specific training, or test-time optimization.

Vision--language models (VLMs) provide a potential route toward this strict
setting. CLIP supports language-guided visual transfer
\cite{radford2021clip}, and open-vocabulary methods convert image--text
similarity into dense predictions
\cite{rao2022denseclip,ding2022decoupling,zhou2023zegclip,cho2024catseg,qin2023freeseg,wang2024use}.
Nevertheless, most existing methods still learn from seen-class masks, while
supervised predictors
\cite{xie2021segformer,cheng2022mask2former} and SAM~\cite{kirillov2023sam}
also derive their spatial priors from mask supervision. Pathology-specific
models such as CONCH and CPLIP narrow the image--text domain gap
\cite{lu2024conch,javed2024cplip}, but their frozen similarity maps remain
fragmented and spatially imprecise. Moreover, intra-class morphological
variation and cross-class similarity in H\&E images cause different VLMs to
produce complementary yet conflicting errors. Self-supervised ViTs provide
label-free appearance consistency
\cite{caron2021dino,he2022mae,zhou2022ibot,oquab2024dinov2}, but visual
similarity alone may also propagate incorrect semantic labels. Label-free segmentation must therefore integrate language semantics, stain
morphology, and self-supervised structure without allowing uncertain evidence
to overwrite reliable predictions.

Accordingly, we propose TopoPath-Zero, a training-free
framework that integrates fixed class-aware multi-VLM
arbitration, H\&E stain-topology refinement, and VLM-guided
TAS growth. Complementary Dual-DINO and source-aware
DINOv3 rescue~\cite{simeoni2026dinov3} recover missed stroma under pathology
plausibility constraints, followed by class-aware
topology cleanup.

The main contributions are summarized as follows:

\begin{itemize}
\item To the best of our knowledge, we are the first to formulate zero-shot histopathology tissue segmentation without target annotations or
task-specific training as label-free multi-source reasoning.

\item We propose interpretable Multi-VLM Semantic Arbitration, stain-topology
refinement, coarse-to-fine TAS growth, and complementary Dual-DINO/DINOv3
rescue without learned fusion.

\item Experiments on LUAD-HistoSeg and GCSS-WSSS demonstrate that our method
outperforms state-of-the-art zero-shot segmentation methods, while producing
more accurate and coherent tissue masks.

\end{itemize}
\section{Related Work}
\subsection{Zero-Shot and Open-Vocabulary Semantic Segmentation}

CLIP establishes language-guided transfer to unseen visual concepts
\cite{radford2021clip}. LSeg extends this alignment to pixel representations,
while DenseCLIP introduces pixel--text matching and contextual prompting
\cite{li2022lseg,rao2022denseclip}. Building on CLIP, ZegCLIP, CAT-Seg,
Mask-Adapted CLIP, SAN, and DeOP improve unseen-category segmentation through
adaptation, cost aggregation, or trainable mask modules
\cite{zhou2023zegclip,cho2024catseg,liang2023maskadaptedclip,xu2023san,han2023deop}.
Region-centric methods instead decouple grouping and classification, unify
segmentation tasks, or learn universal segment embeddings
\cite{ding2022decoupling,qin2023freeseg,wang2024use}. In medical segmentation,
AcZeroTS further improves text--mask consistency through multimodal alignment
\cite{tang2025aczerots}.

Despite these advances, most methods train dense components on labeled seen
categories. Mask-Adapted CLIP and USE use mined or curated segment--text pairs,
whereas SegGPT relies on heterogeneous mask supervision and in-context mask
examples \cite{wang2023seggpt}. In pathology, AcZeroTS reduces annotation by
active selection but still trains on selected seen-class masks
\cite{tang2025aczerots}; ZSPMLG learns local-to-global experts from seen
categories for text-guided transfer \cite{ye2026zspmlg}. Thus, these methods
support open-vocabulary inference but not our ``strict zero-shot'' setting:
no target annotations, task-specific segmentation training, or test-time
optimization, with all encoders frozen
(Fig.~\ref{fig:paradigm-comparison}).

\subsection{Pathology Foundation Models and Training-Free Refinement}

Pathology foundation models provide domain-specific semantic and structural
priors. CONCH and CPLIP learn vision--language alignment from pathology
image--text data \cite{lu2024conch,javed2024cplip}, whereas UNI and RetCCL
acquire transferable representations through large-scale self-supervision
\cite{wang2023retccl,chen2024uni}. DINO, MAE, and iBOT similarly learn
transferable patch features \cite{caron2021dino,he2022mae,zhou2022ibot}.
For WSI question answering, HistoSelect retrieves relevant tissue regions
coarse-to-fine \cite{huang2026histoselect}, while DINOv2 provides robust
appearance features \cite{oquab2024dinov2}. Nevertheless, frozen VLM
affinities remain fragmented and class-biased, and visual similarity alone
cannot reliably distinguish tumor, lymphoid tissue, necrosis, and stroma.

TopoPath-Zero addresses these limitations by treating VLM semantics, H\&E
morphology, superpixel topology, and self-supervised structure as
complementary evidence. Fixed class-aware arbitration and conservative rescue
gates repair fragmented boundaries and recover missed stroma without adapter
tuning, pseudo-label training, or test-time optimization.

\begin{figure*}[t]
    \centering
    \includegraphics[width=\textwidth]{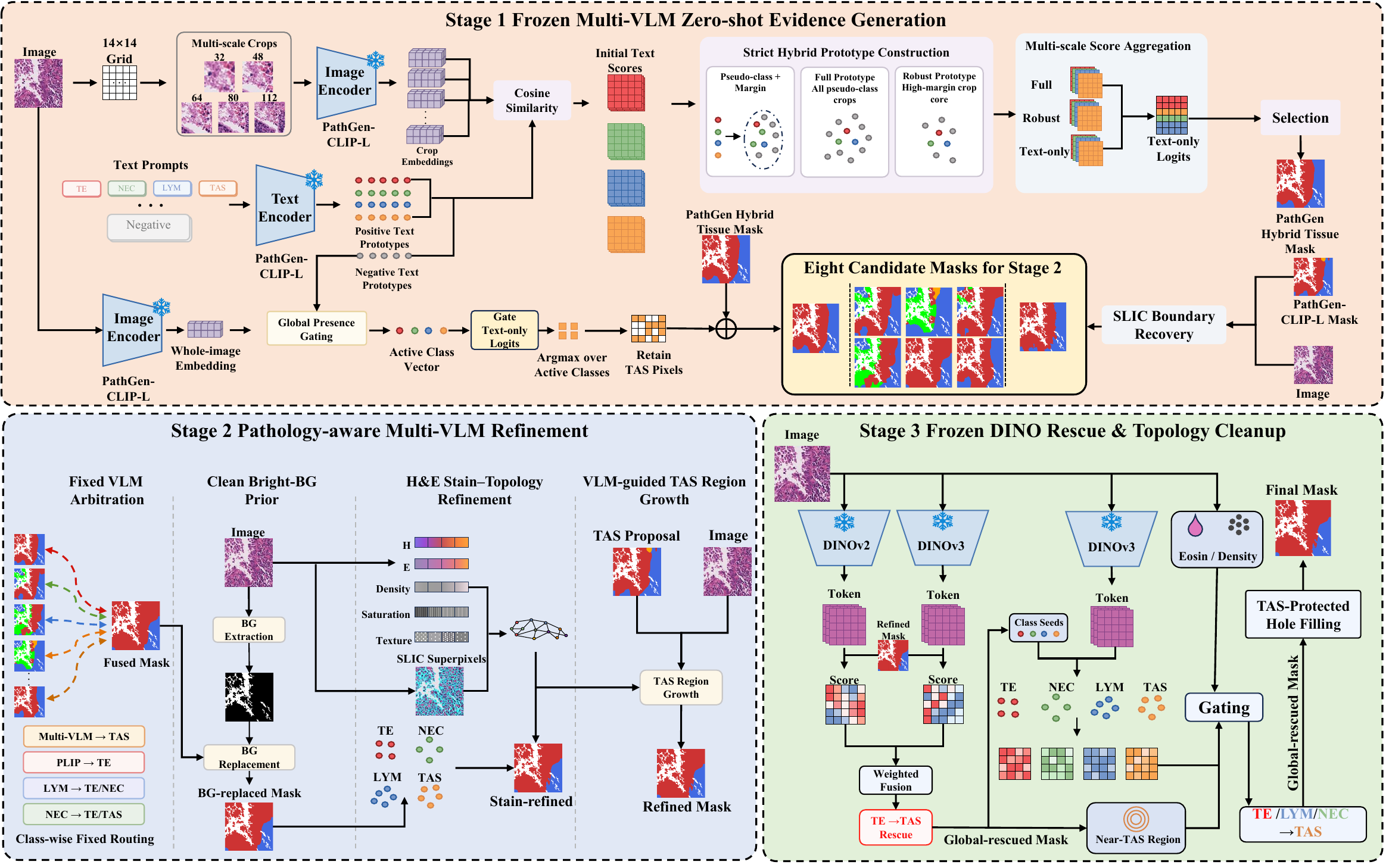}
    \caption{TopoPath-Zero overview. Six frozen pathology VLM configurations produce six masks, while SLIC refinement and a BiomedCLIP--QuiltNet ensemble provide two derived masks. The resulting evidence undergoes class-aware arbitration, stain-topology refinement, TAS growth, Dual-DINO rescue, and topology cleanup. All stages run without target annotations or parameter updates.}
    \label{fig:framework}
\end{figure*}
\section{Method}
\label{sec:method}

\subsection{Overview}

As shown in Fig.~\ref{fig:framework}, given an H\&E image $I$ and tissue set $\mathcal{C}$, TopoPath-Zero predicts
$Y\in\{0,\ldots,|\mathcal{C}|\}^{H\times W}$, where $0$ denotes background.
Six frozen pathology VLM configurations and two derived masks form eight
candidates. Fixed arbitration, stain-topology refinement, TAS growth, two
frozen-DINO rescues, and topology cleanup successively update the mask while
copying unmatched labels forward. No stage uses target labels, parameter
updates, adapters, or test-time optimization.

The pipeline is conservative: VLMs determine tissue identity, stain and
superpixel cues correct local inconsistencies, and self-supervised features
recover stroma. Each stage updates eligible pixels and copies all others
forward, preventing morphology from overriding unsupported semantics. Modules
exchange only masks, image statistics, and cosine preference maps, so each
change can be traced to a semantic nomination and local plausibility test.

\subsection{Frozen Multi-VLM Semantic Evidence}

\paragraph{Multi-scale semantic fields.}
For a frozen VLM $M_l$, the affinity between crop $x_i^s$ at scale $s$ and class prompt $q_c$ is
\begin{equation}
a_{i,l,c}^{s}=
\cos\!\left(\operatorname{Norm}(E_I^l(x_i^s)),
            \operatorname{Norm}(E_T^l(q_c))\right).
\label{eq:vlm-affinity}
\end{equation}
Placing the crop scores on the sampling grid gives $A_{l,c}^s$, from which the dense multi-scale field is obtained as
\begin{equation}
A_{l,c}(u)=\frac{1}{|\mathcal S|}\sum_{s\in\mathcal S}
\operatorname{Up}\!\left(A_{l,c}^s\right)(u),
\label{eq:multiscale-field}
\end{equation}
where $\operatorname{Up}$ is bilinear interpolation. All configurations share
a $14\times14$ grid and $\mathcal{S}=\{32,48,64,80,112\}$, making their fields
directly comparable without learned projection.
Small crops preserve narrow tissue boundaries, whereas larger crops provide
context for distinguishing morphologically similar compartments. Averaging
the aligned fields retains both cues and avoids choosing a dataset-specific
operating scale.

\paragraph{Strict hybrid anchor.}
PathGen-CLIP-L serves as the anchor. At scale $s$, its text scores assign each crop $i$ to a pseudo-class $\hat c_i^s$ with top-two margin $m_i^s$. For each
class $c$, let $\mathcal I_c^s=\{i\mid\hat c_i^s=c\}$. We construct a full prototype from all assigned crops and, when $|\mathcal I_c^s|\geq4$, a robust
prototype from the $\max(4,\lceil|\mathcal I_c^s|/2\rceil)$ highest-margin crops:
\begin{equation}
p_c^{f,s}=\operatorname{Norm}\!\left(
\sum_{i\in\mathcal I_c^s}v_i^s\right),
\quad
p_c^{r,s}=\operatorname{Norm}\!\left(
\sum_{i\in\mathcal I_c^{r,s}}m_i^s v_i^s\right).
\label{eq:hybrid-prototype}
\end{equation}
The hybrid crop score averages text and visual-prototype evidence:
\begin{equation}
F_{i,c}^{q,s}=\tfrac{1}{2}\!
\left[a_{i,c}^{s}+\cos(v_i^s,p_c^{q,s})\right],
\qquad q\in\{f,r\}.
\label{eq:hybrid-score}
\end{equation}
Classes without assigned crops retain their text prototypes; small sets use
the full branch's mean. Robust fields serve TE/TAS and full fields serve the
more heterogeneous NEC/LYM.

A whole-image branch marks class $c$ as active when $\cos(g,t_c^+)-\cos(g,t_c^-)\geq0$; inactive classes are excluded only from
the text-only logits. Let $Y^f$, $Y^r$, and $Y^{\mathrm{pres}}$ denote the full, robust, and presence-gated predictions, respectively. The resulting
anchor is
\begin{equation}
Y_{\mathrm{base}}(u)=
\begin{cases}
\mathrm{TAS}, & Y^{\mathrm{pres}}(u)=\mathrm{TAS},\\
Y^r(u), & Y^r(u)\in\{\mathrm{TE},\mathrm{TAS}\},\\
Y^f(u), & \text{otherwise}.
\end{cases}
\label{eq:pathgen-anchor}
\end{equation}
Thus, presence gating changes only TAS, while robust and full prototypes trade
confidence against intra-class coverage.

The eight-mask pool comprises the PathGen anchor; BiomedCLIP, PathCLIP, PLIP, and QuiltNet predictions; SLIC-refined PathGen-CLIP-L~\cite{achanta2012slic}; an equal-probability
BiomedCLIP--QuiltNet ensemble; and PathGen-CLIP-B. The pool therefore contains six frozen VLM configurations and two derived masks, rather than eight
independent VLMs.

\subsection{Fixed Multi-VLM Semantic Arbitration}

Starting from the PathGen anchor, the fixed operator
$Y_{\mathrm{fuse}}=\mathcal R(\mathcal Y_{\mathrm{cand}})$ applies the eight
ordered class-specific rules below once, without learned weights or
target-task calibration.

For GCSS-WSSS, we retain the same ordered routing structure but
instantiate it in the native GCSS-WSSS taxonomy. The semantic
correspondence used to transfer the routing structure is $\phi(\mathrm{TE})=\mathrm{TUM},\qquad
\phi(\mathrm{LYM})=\mathrm{LS},\qquad
\phi(\mathrm{TAS})=\mathrm{DS},\qquad
\phi(\mathrm{NEC})=\mathrm{NEC}$.

Let $Y_{\mathrm{G}}^{(0)}=Y_{\mathrm{base}}^{\mathrm{G}}$ denote
the initial GCSS-WSSS prediction. The corresponding routing update is
\begin{equation}
Y_{\mathrm{G}}^{(k)}(u)=
\begin{cases}
c_{\mathrm{G},k}^{\mathrm{dst}},
& u\in\Omega_{\mathrm{G},k},\\
Y_{\mathrm{G}}^{(k-1)}(u),
& \text{otherwise},
\end{cases}
\qquad
Y_{\mathrm{G,fuse}}=Y_{\mathrm{G}}^{(8)},
\label{eq:GCSS-WSSS-ordered-routing}
\end{equation}
where the destination classes are $\left(
c_{\mathrm{G},1}^{\mathrm{dst}},
\ldots,
c_{\mathrm{G},8}^{\mathrm{dst}}
\right)
=
\left(
\mathrm{DS},
\mathrm{DS},
\mathrm{TUM},
\mathrm{DS},
\mathrm{TUM},
\mathrm{TUM},
\mathrm{NEC},
\mathrm{DS}
\right)$.

Specifically, the GCSS-WSSS routing sets are
\begin{align}
\Omega_{\mathrm{G},1}
&=
\{u\mid
Y_{\mathrm{Biomed}}^{\mathrm{G}}(u)=\mathrm{DS}\},
\nonumber\\
\Omega_{\mathrm{G},2}
&=
\{u\mid
Y_{\mathrm{PathCLIP}}^{\mathrm{G}}(u)=\mathrm{DS}\},
\nonumber\\
\Omega_{\mathrm{G},3}
&=
\{u\mid
Y_{\mathrm{PLIP}}^{\mathrm{G}}(u)=\mathrm{TUM}\},
\nonumber\\
\Omega_{\mathrm{G},4}
&=
\{u\mid
Y_{\mathrm{SLIC\text{-}PGL}}^{\mathrm{G}}(u)=\mathrm{DS}\},
\nonumber\\
\Omega_{\mathrm{G},5}
&=
\{u\mid
Y_{\mathrm{G}}^{(4)}(u)=\mathrm{LS},\
Y_{\mathrm{Quilt}}^{\mathrm{G}}(u)=\mathrm{TUM}\},
\nonumber\\
\Omega_{\mathrm{G},6}
&=
\{u\mid
Y_{\mathrm{G}}^{(5)}(u)=\mathrm{NEC},\
Y_{\mathrm{BQ}}^{\mathrm{G}}(u)=\mathrm{TUM}\},
\nonumber\\
\Omega_{\mathrm{G},7}
&=
\{u\mid
Y_{\mathrm{G}}^{(6)}(u)=\mathrm{LS},\
Y_{\mathrm{PGB}}^{\mathrm{G}}(u)=\mathrm{NEC}\},
\nonumber\\
\Omega_{\mathrm{G},8}
&=
\{u\mid
Y_{\mathrm{G}}^{(7)}(u)=\mathrm{NEC},\
Y_{\mathrm{PLIP}}^{\mathrm{G}}(u)=\mathrm{DS}\}.
\label{eq:GCSS-WSSS-routing-sets}
\end{align}

The GCSS-WSSS-specific SM class has no direct counterpart in the LUAD
taxonomy and is therefore handled separately by expert majority
consensus. Let $\mathcal{E}$ denote the set of expert predictions and
define $V_{\mathrm{SM}}(u)
=
\sum_{e\in\mathcal{E}}
\mathbb{I}\!\left[
Y_e^{\mathrm{G}}(u)=\mathrm{SM}
\right]$.

The final GCSS-WSSS prediction is
\begin{equation}
Y_{\mathrm{GCSS-WSSS}}(u)=
\begin{cases}
\mathrm{SM},
&
V_{\mathrm{SM}}(u)>\dfrac{|\mathcal{E}|}{2},\\[5pt]
Y_{\mathrm{G,fuse}}(u),
&
\text{otherwise}.
\end{cases}
\label{eq:GCSS-WSSS-final-routing}
\end{equation}
Therefore, TUM, LS, DS, and NEC follow the transferred ordered-routing
rules, whereas SM is assigned only when it receives a strict majority
of the expert predictions. Ties and non-majority cases retain the
ordered-routing result.

\paragraph{Bright-background replacement.}
Because the VLMs predict only tissue classes, bright background is extracted from grayscale intensity $G$ as $B=\operatorname{RemoveSmall}
\bigl(\mathbf 1[G>\tau_g];\tau_a\bigr)$.

Pixels in $B$ become background; other background predictions take the nearest
tissue label. We use $\tau_g=200$ and remove bright components below $50$
pixels.

\subsection{Stain-Topology Refinement and TAS Growth}

\paragraph{Stain-topology correction.}
The descriptor $h(u)=[H(u),E(u),D(u),S(u),T(u)]$ contains hematoxylin, eosin,
nuclear density, saturation, and texture. Channels use image-wise robust
normalization, with density derived from Otsu-thresholded hematoxylin.
Median prototypes $\mu_c$ use eroded class cores and require $32$ pixels.

For each SLIC region $G_j$, the morphological distance to class $c$ is
\begin{equation}
d_{j,c}=\frac{1}{5}\left\|
\frac{\operatorname{med}_{u\in G_j}h(u)-\mu_c}{\sigma}
\right\|_2^2,
\label{eq:stain-distance}
\end{equation}
where $\sigma$ lower-bounds the image-wise median absolute deviation by $0.08$.
Only superpixels below $98\%$ class purity are tested against valid classes in
a $9\times9$ neighborhood. Replacement requires the stain-density gate
$\Pi_c$ and margin $\eta=0.35$:
\begin{equation}
\begin{gathered}
c^* = \arg\min_{c\in\mathcal N_j} d_{j,c},\\
d_{j,c^*}+0.35 < d_{j,c_{\mathrm{cur}}},\\
\Pi_{c^*}(G_j) = 1.
\end{gathered}
\label{eq:stain-gate}
\end{equation}
Pure regions and invalid prototypes remain unchanged; morphology therefore
corrects only locally implausible mixed regions.
All normalization statistics and class prototypes are computed within the
current image. Consequently, the correction adapts to slide-specific stain
intensity without importing target-set statistics or comparing a test image
with other cases.

\paragraph{VLM-guided TAS growth.}
To recover TAS regions absorbed by TE, the raw PathGen-CLIP-L TAS prediction
provides an independent proposal:
\begin{equation}
\Omega_{\mathrm{nom}}=\{u\mid
Y_{\mathrm{stain}}(u)=\mathrm{TE},\
Y_{\mathrm{PGL}}(u)=\mathrm{TAS}\}.
\label{eq:tas-nomination}
\end{equation}
Nominations within an $11\times11$ TAS dilation are inserted first. We then
augment $h$ with orientation coherence and process coarse-to-fine SLIC
partitions. A neighboring TE-dominated region $G_j^s$ is converted only if
\begin{equation}
d_{j,\mathrm{TAS}}^s+\eta_j^s<d_{j,\mathrm{TE}}^s,
\qquad
\Pi_{\mathrm{TAS}}^s(G_j^s)=1.
\label{eq:tas-growth}
\end{equation}
Only $\mathrm{TE}\!\rightarrow\!\mathrm{TAS}$ is allowed. Supported/unsupported
margins are $0.08/0.22$ coarsely and $-0.03/0.12$ finely. Eosin, density, and
fine-scale coherence gates prevent unconstrained expansion; the negative
margin applies only to proposal-supported boundaries.
Restricting nominations to TE pixels makes TAS recovery directional: the VLM
identifies candidate omissions, whereas multiscale morphology determines their
admissible extent across coarse and fine partitions. Proposal support relaxes
only boundary margins and never
bypasses stain, density, or coherence gates, so uncertain semantic evidence
cannot directly overwrite other tissue classes.

\begin{table*}[t]
\centering
\setlength{\tabcolsep}{4pt}
\begin{tabular}{@{}lcccccccc@{}}
\toprule
& \multicolumn{4}{c}{LUAD-HistoSeg}
& \multicolumn{4}{c}{GCSS-WSSS} \\
\cmidrule(lr){2-5} \cmidrule(lr){6-9}
Method & mIoU & mDice & fg-mIoU & PA & mIoU & mDice & fg-mIoU & PA \\
\midrule
OpenCLIP ViT-B/16~\cite{cherti2023openclip}
& 28.90 & 40.54 & 20.59 & 47.28 & 15.11 & 24.19 & 15.95 & 33.30 \\
BiomedCLIP~\cite{zhang2023biomedclip}
& 41.88 & 57.36 & 36.82 & 59.17 & 21.11 & 33.39 & 23.16 & 38.04 \\
PLIP~\cite{huang2023plip}
& 31.08 & 45.42 & 23.32 & 42.51 & 15.46 & 25.96 & 16.38 & 27.83 \\
QuiltNet~\cite{ikezogwo2023quilt1m}
& 40.11 & 53.74 & 34.60 & 57.44 & 18.80 & 29.97 & 20.38 & 32.53 \\
PathCLIP~\cite{zheng2025pathclip}
& 39.52 & 55.00 & 33.87 & 54.25 & 15.30 & 25.47 & 16.19 & 26.25 \\
PathGen-CLIP-B~\cite{sun2025pathgen}
& 41.31 & 55.49 & 36.11 & 59.01 & 20.24 & 31.71 & 22.11 & 32.58 \\
PathGen-CLIP-L~\cite{sun2025pathgen}
& 50.24 & 66.01 & 47.27 & 67.76 & 33.94 & 49.04 & 38.96 & 57.12 \\
EM-Dirichlet~\cite{martin2024transductive}
& 41.74 & 57.25 & 36.64 & 59.04 & 21.69 & 34.09 & 23.85 & 38.31 \\
Hard-EM-Dirichlet~\cite{martin2024transductive}
& 41.82 & 57.32 & 36.74 & 59.29 & 22.27 & 34.88 & 24.55 & 39.37 \\
\textbf{TopoPath-Zero}
& \textbf{58.21} & \textbf{73.52} & \textbf{57.35} & \textbf{72.81}
& \textbf{35.01} & \textbf{49.62} & \textbf{39.84} & \textbf{57.84} \\
\bottomrule
\end{tabular}
\caption{Comparison with frozen and transductive zero-shot tissue segmentation
methods on LUAD-HistoSeg and GCSS-WSSS. mIoU and mDice denote class-averaged
intersection over union and Dice score, respectively; fg-mIoU excludes the
background class, and PA denotes pixel accuracy. The best result for each
metric is shown in bold.}
\label{tab:zs-comparison}
\end{table*}

\subsection{Frozen DINO Rescue and Topology Cleanup}

\paragraph{Dual-DINO global rescue.}
Because local growth cannot recover disconnected stroma, we pool
$Y_{\mathrm{grow}}$ onto frozen DINO token grids and construct
image-adaptive prototypes from high-purity class tokens:
\begin{equation}
\begin{aligned}
p_{d,c}&=\operatorname{Norm}\!\left(
\sum_k \rho_{c,k}\mathbf 1[\rho_{c,k}\geq\gamma]f_{d,k}
\right),\\
\Delta_{d,c\rightarrow\mathrm{TAS}}(u)
&=\cos(f_d(u),p_{d,\mathrm{TAS}})
-\cos(f_d(u),p_{d,c}).
\end{aligned}
\label{eq:dino-rescue}
\end{equation}
Here, $d$ indexes DINOv2/DINOv3, and $\rho_{c,k}$ is the fraction of class
$c$ in the mask cell aligned with normalized token $f_{d,k}$. Tokens with
$\rho_{c,k}\geq0.55$ form per-encoder TE/TAS prototypes. Their preference
maps are combined as
$\Delta_{\mathrm{global}}
=\Delta_{\mathrm{DINOv2}}+1.4\Delta_{\mathrm{DINOv3}}$, without directly
mixing the two feature spaces. The global rescue is
\begin{equation}
Y_{\mathrm{global}}(u)=
\begin{cases}
\mathrm{TAS}, &
\substack{Y_{\mathrm{grow}}(u)=\mathrm{TE},\\
\Delta_{\mathrm{global}}(u)>\delta_g},\\
Y_{\mathrm{grow}}(u), & \text{otherwise},
\end{cases}
\label{eq:global-rescue}
\end{equation}
where $\delta_g=-0.0025$. Without a connectivity constraint, this branch
recovers distant TE-confused stroma. The subsequent source-aware branch
revisits TE and additionally handles NEC and LYM near existing TAS.
The two encoders remain in separate feature spaces: only their normalized
preference margins are combined. DINOv2 contributes stable global structure,
while the stronger DINOv3 field supplies finer tissue discrimination; neither
feature map is projected or trained for the target task.
Thus, frozen DINO evidence enters only after semantic and morphological
refinement.

\paragraph{Source-aware rescue and cleanup.}
A second branch constructs image-adaptive DINOv3 prototypes for all four
tissue classes from $Y_{\mathrm{global}}$. Let
\begin{equation}
\begin{aligned}
\Omega_{\mathrm{TAS}}
&=\{u\mid Y_{\mathrm{global}}(u)=\mathrm{TAS}\},\\
\mathcal N_{\mathrm{TAS}}^{11}
&=\operatorname{Dilate}(\Omega_{\mathrm{TAS}};K_{11}),\\
K_{11}&=\mathbf 1_{11\times11}.
\end{aligned}
\label{eq:tas-neighborhood}
\end{equation}
For $c\in\{\mathrm{TE},\mathrm{NEC},\mathrm{LYM}\}$, a
$c\!\rightarrow\!\mathrm{TAS}$ conversion is accepted only if
\begin{equation}
\begin{gathered}
\Delta_{\mathrm{DINOv3},c\rightarrow\mathrm{TAS}}(u) > \delta_c,\\
u \in \mathcal N_{\mathrm{TAS}}^{11},\\
E(u) \geq \tau_e,\qquad D(u) \leq \tau_d.
\end{gathered}
\label{eq:source-aware}
\end{equation}
Margins for TE, NEC, and LYM are $0.005$, $0.05$, and $0.03$; gates require
eosin above the 30th percentile and density below the 78th percentile.
The neighborhood restriction confines conversions to established stromal
context.

Cleanup relabels TE/NEC/LYM components below $56$ pixels using a
$13\times13$ ring. Under the configured TAS threshold of $18$ pixels, the
protection rule retains TAS components of $4$--$17$ pixels and relabels only
smaller ones. Background holes up to $128$ pixels are filled, producing
$Y_{\mathrm{final}}$. This asymmetric cleanup removes isolated noise while
preserving small stromal structures and regularizing tissue connectivity.
Applying cleanup last avoids disturbing earlier class-aware decisions.
\begin{figure*}[!t]
    \centering
    \includegraphics[width=0.96\textwidth]{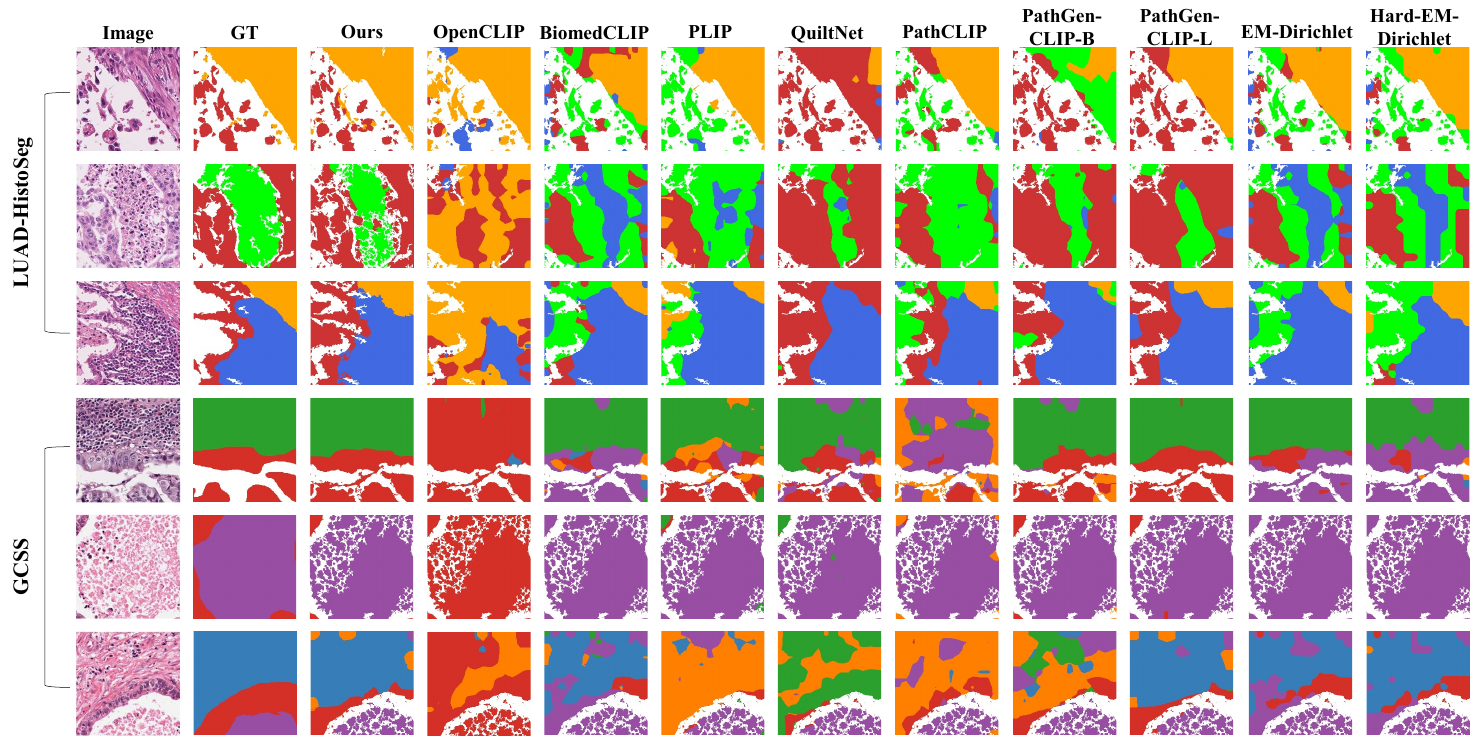}
    \caption{Qualitative comparison. LUAD-HistoSeg: TE (red), NEC
    (green), LYM (blue), TAS (orange); GCSS-WSSS: TUM (red), LS (green),
    DS (blue), SM (orange), NEC (purple). White denotes background
    or BG/OTR.}
    \label{fig:qualitative-comparison}

    \begin{minipage}{\textwidth}
    \centering
    \vspace{3pt}

    \begingroup
    \fontsize{9}{11}\selectfont
    \setlength{\tabcolsep}{2pt}
    \begin{tabular}{@{}l*{13}{c}@{}}
    \toprule
    & \multicolumn{5}{c}{Components}
    & \multicolumn{4}{c}{LUAD-HistoSeg}
    & \multicolumn{4}{c}{GCSS-WSSS} \\
    \cmidrule(lr){2-6}\cmidrule(lr){7-10}\cmidrule(lr){11-14}
    Variant & SA & STR & GDR & SDR & TC
    & mIoU & mDice & fg-mIoU & PA
    & mIoU & mDice & fg-mIoU & PA \\
    \midrule
    PathGen-CLIP-L
    & \xmark & \xmark & \xmark & \xmark & \xmark
    & 50.00 & 65.58 & 46.64 & 67.47
    & 33.94 & 49.04 & 38.96 & 57.12 \\

    $+$ semantic arbitration
    & \cmark & \xmark & \xmark & \xmark & \xmark
    & 56.99 & 72.42 & 55.70 & 71.41
    & 34.10 & 48.86 & 38.77 & 56.76 \\

    $+$ stain-topology refinement
    & \cmark & \cmark & \xmark & \xmark & \xmark
    & 57.20 & 72.63 & 56.10 & 71.84
    & 34.15 & 48.89 & 38.81 & 56.81 \\

    $+$ global Dual-DINO rescue
    & \cmark & \cmark & \cmark & \xmark & \xmark
    & 58.09 & 73.42 & 57.21 & 72.81
    & 34.17 & 48.90 & 38.84 & 56.80 \\

    $+$ source-aware DINOv3 rescue
    & \cmark & \cmark & \cmark & \cmark & \xmark
    & 58.15 & 73.48 & 57.29 & 72.78
    & 34.77 & 49.45 & 39.55 & 57.54 \\

    \textbf{TopoPath-Zero}
    & \cmark & \cmark & \cmark & \cmark & \cmark
    & \textbf{58.21} & \textbf{73.52}
    & \textbf{57.35} & \textbf{72.81}
    & \textbf{35.01} & \textbf{49.62} & \textbf{39.84} & \textbf{57.84} \\
    \bottomrule
    \end{tabular}
    \par
    \endgroup

    \captionof{table}{Evaluated cumulative component ablation. SA: semantic arbitration; STR: stain-topology refinement including VLM-guided TAS growth; GDR: global Dual-DINO rescue; SDR: source-aware DINOv3 rescue; TC: topology cleanup. For GCSS-WSSS, the shared downstream operators use the fixed role correspondence TUM$\leftrightarrow$TE, LS$\leftrightarrow$LYM, DS$\leftrightarrow$TAS, and NEC$\leftrightarrow$NEC; SM retains the strict-majority semantic arbitration result.}
    \label{tab:ablation-core}
    \end{minipage}
\end{figure*}

\section{Experiments}
\subsection{Experimental Setup}
\paragraph{Datasets.}
We evaluate on two public H\&E datasets: 307 LUAD-HistoSeg patches labeled as
TE, NEC, LYM, and TAS~\cite{han2022multi}, and 314 released GCSS-WSSS test patches
with TUM, LS, DS, SM, and NEC~\cite{feng2025wave}. GCSS-WSSS ``other'' pixels are
merged with background. The datasets differ in organ, stain, and taxonomy.

\paragraph{Zero-shot Protocol.}
All models remain frozen throughout evaluation. We use no target training
images, pixel- or image-level labels, support masks, or test-time optimization.
Tissue categories are specified only by text prompts, and ground truth is
accessed only to report mIoU, mDice, fg-mIoU, PA, and class-wise IoU.

\paragraph{Implementation Details.}
We implement TopoPath-Zero in PyTorch on one RTX 3090 using the six frozen VLM configurations, DINOv2, and DINOv3 defined in the Method section. Crops use $\{32,48,64,80,112\}$ pixels on a $14{\times}14$ grid. Dual-DINO rescue uses $\gamma=0.55$ and $\Delta_{\mathrm{DINOv2}}+1.4\Delta_{\mathrm{DINOv3}}$; source-aware margins are $0.005/0.05/0.03$ with an $11$-pixel TAS window. 
\subsection{Comparison with Zero-Shot Methods}

We compare TopoPath-Zero with nine frozen or transductive
zero-shot baselines, including general-purpose and pathology-specific
VLMs and two EM-Dirichlet variants. The strongest individual frozen
model, PathGen-CLIP-L, achieves 50.24\% and 33.94\% mIoU on
LUAD-HistoSeg and GCSS-WSSS, respectively. TopoPath-Zero raises
these to 58.21\% and 35.01\%, yielding gains of 7.97 and 1.07
percentage points. These results demonstrate the advantage of
combining frozen semantic cues with structural refinement over
using a single VLM. Fig.~\ref{fig:qualitative-comparison} further
shows reduced fragmentation and class confusion, with more
coherent tissue regions and clearer boundaries.
\subsection{Ablation Studies}
We conduct ablations with the same frozen models, prompts, and inference
settings to examine the contribution of each component.

\paragraph{Core components.}
Table~\ref{tab:ablation-core} presents cumulative results
with the same PathGen-CLIP-L initialization. mIoU
progressively increases from 50.00\% to 56.99\%, 57.20\%,
58.09\%, 58.15\%, and 58.21\% on LUAD-HistoSeg, and from
33.94\% to 34.10\%, 34.15\%, 34.17\%, 34.77\%, and 35.01\%
on GCSS-WSSS, despite slight fluctuations in other metrics
after early stages. Semantic arbitration yields the largest
gain on LUAD-HistoSeg, while source-aware rescue and
topology cleanup contribute most on GCSS-WSSS, refining
uncertain regions without disrupting reliable predictions.
\begin{table}[t]
\centering
\setlength{\tabcolsep}{1mm}
\begin{tabular}{@{}lcccc@{}}
\toprule
Fusion strategy & mIoU & mDice & fg-mIoU & PA \\
\midrule
Anchor only
& 50.00 & 65.58 & 46.64 & 67.47 \\
Anchor + BiomedCLIP
& 48.43 & 63.83 & 45.00 & 66.28 \\
Uniform score avg.
& 48.43 & 63.83 & 45.00 & 66.28 \\
Majority voting
& 48.87 & 64.29 & 45.21 & 66.43 \\
Fixed class-aware SA
& 56.99 & 72.42 & 55.70 & 71.41 \\
\textbf{SA + refinement}
& \textbf{58.21} & \textbf{73.52}
& \textbf{57.35} & \textbf{72.81} \\
\bottomrule
\end{tabular}
\caption{Ablation of zero-shot semantic fusion strategies
on LUAD-HistoSeg. Anchor denotes PathGen-CLIP-L;
SA denotes semantic arbitration.
All variants use frozen VLMs without target labels.}
\label{tab:ablation-arbitration}
\end{table}

\paragraph{Semantic arbitration.}
To distinguish model diversity from evidence routing,
Table~\ref{tab:ablation-arbitration} compares five fusion
configurations. Adding BiomedCLIP or uniformly averaging
scores reduces mIoU from 50.00\% to 48.43\%, while majority
voting slightly recovers it to 48.87\%. Fixed class-aware
arbitration raises mIoU to 56.99\%, confirming tissue-dependent
source reliability. Further refinement yields 58.21\% mIoU,
73.52\% mDice, 57.35\% fg-mIoU, and 72.81\% PA.
Unlike averaging or voting, fixed routing preserves
class-specialized predictions and protects reliable evidence
from weaker sources, improving region recognition and
structural delineation.

\begin{table}[t]
\centering
\setlength{\tabcolsep}{2pt}
\renewcommand{\arraystretch}{1.08}
\begin{tabular}{@{}p{0.38\columnwidth}ccccc@{}}
\toprule
& & & &
\multicolumn{2}{c}{mIoU (\%)} \\
\cmidrule(lr){5-6}
Variant & STC & Nom. & Growth & LUAD & GCSS \\
\midrule
Semantic arbitration
& \xmark & \xmark & --    & 56.99 & 34.10 \\
Stain correction
& \cmark & \xmark & --    & 56.96 & 34.12 \\
$+$ VLM nomination
& \cmark & \cmark & --    & 57.06 & 34.13 \\
$+$ coarse growth
& \cmark & \cmark & C     & 57.14 & 34.14 \\
Full refinement
& \cmark & \cmark & C$+$F & 57.20 & 34.15 \\
\bottomrule
\end{tabular}
\caption{Ablation of stain-topology correction (STC) and VLM-guided
TAS/DS growth. All variants start from the same semantic-arbitration
mask and are evaluated before DINO rescue. Nom. denotes PathGen-CLIP-L
nomination; C and F denote coarse and fine SLIC growth.}
\label{tab:ablation-stain-growth}
\end{table}
\paragraph{Stain-topology refinement and region growth.}
Table~\ref{tab:ablation-stain-growth} shows that stain-topology correction
slightly reduces LUAD-HistoSeg mIoU from 56.99\% to 56.96\%, while improving
GCSS-WSSS from 34.10\% to 34.12\%. VLM nomination and coarse-to-fine
SLIC growth progressively raise mIoU to 57.20\% and 34.15\%,
respectively, yielding gains of 0.21 and 0.05 percentage points over
semantic arbitration. These results indicate that VLM nomination recovers
candidate omissions, while stain and regional constraints restrict
expansion to morphologically compatible regions.

\begin{table}[t]
\centering
\setlength{\tabcolsep}{2pt}
\renewcommand{\arraystretch}{1.08}
\begin{tabular}{@{}lccccc@{}}
\toprule
& & & &
\multicolumn{2}{c}{mIoU (\%)} \\
\cmidrule(lr){5-6}
Variant & GDR & SDR & Gates & LUAD & GCSS \\
\midrule
No rescue
& --      & \xmark & --    & 57.20 & 34.15 \\
DINOv2 GDR
& D2      & \xmark & --    & 57.74 & 34.16 \\
DINOv3 GDR
& D3      & \xmark & --    & 57.82 & 34.16 \\
Dual-DINO GDR
& D2$+$D3 & \xmark & --    & 58.09 & 34.17 \\
$+$ DINOv3 SDR
& D2$+$D3 & \cmark & --    & 58.11 & 34.50 \\
$+$ Stain gate
& D2$+$D3 & \cmark & S     & 58.13 & 34.65 \\
Full rescue
& D2$+$D3 & \cmark & S$+$N & 58.15 & 34.77 \\
\bottomrule
\end{tabular}
\caption{Ablation of global DINO rescue (GDR), source-aware
DINOv3 rescue (SDR), and conversion gates. All variants use
the same stain/region-refined mask and are evaluated before
topology cleanup. D2/D3 denote DINOv2/DINOv3; S/N denote
stain/neighborhood gates.}
\label{tab:ablation-dino}
\end{table}

\paragraph{Frozen-DINO rescue and conversion gates.}
Table~\ref{tab:ablation-dino} shows that DINOv3 slightly outperforms DINOv2,
while their combination raises mIoU to 58.09\% and 34.17\% on LUAD-HistoSeg
and GCSS-WSSS. Adding source-aware DINOv3 rescue with stain and neighborhood
gates produces the full results of 58.15\% and 34.77\%, improving over no
DINO rescue by 0.95 and 0.62 percentage points, respectively. This confirms
the complementary value of Dual-DINO evidence and conservative source-aware
conversion.

\begin{table}[t]
\centering
\setlength{\tabcolsep}{1mm}
\begin{tabular}{@{}lcccc@{}}
\toprule
& & & \multicolumn{2}{c}{mIoU (\%)} \\
\cmidrule(lr){4-5}
Cleanup setting & Protect & Fill & LUAD & GCSS \\
\midrule
No cleanup
& \xmark & \xmark & 58.15 & 34.77 \\
Uniform relabeling
& \xmark & \xmark & 58.10 & 34.72 \\
Class-aware relabeling
& \xmark & \xmark & 58.17 & 34.82 \\
$+$ TAS/DS protection
& \cmark & \xmark & 58.19 & 34.91 \\
Full cleanup
& \cmark & \cmark & 58.21 & 35.01 \\
\bottomrule
\end{tabular}
\caption{Ablation of topology cleanup using the same
source-aware DINO output. Relabeling operates on components;
Protect retains small supported TAS/DS components, and
Fill denotes background-hole filling.}
\label{tab:ablation-topology-cleanup}
\end{table}
\paragraph{Topology cleanup.}
Table~\ref{tab:ablation-topology-cleanup} shows that uniform
component relabeling slightly degrades performance, while
class-aware thresholds, TAS/DS protection, and background-hole
filling progressively improve it. Full cleanup achieves
58.21\% and 35.01\% mIoU on LUAD-HistoSeg and GCSS-WSSS,
with gains of 0.06 and 0.24 percentage points over no cleanup,
respectively, highlighting the importance of preserving valid
small stromal structures during topology regularization.
\section{Conclusion}
We present TopoPath-Zero, a training-free framework for zero-shot histopathology tissue segmentation. It integrates class-aware multi-VLM arbitration, stain-guided structural refinement, local prototype reasoning, and DINO-based semantic rescue to refine frozen VLM predictions at inference, without target annotations. On LUAD-HistoSeg and GCSS-WSSS, it consistently outperforms individual pathology VLMs and label-free transductive baselines. Limitations include evaluation on only two adenocarcinoma datasets and inference cost exceeding a single VLM forward pass. Future work will extend to more organs, stains, and scanners, and develop efficient uncertainty-aware calibration.
\section*{Acknowledgments}
This work was supported in part by the Guangxi Natural Science
Foundation (Nos. AB25069496, 2024GXNSFFA010014) and the National
Natural Science Foundation of China (Nos. 62672143, 82360356,
T2541065).
\bibliography{aaai2027}
\end{document}